\pdfoutput=1
\documentclass[10pt,twocolumn,letterpaper]{article}

\PassOptionsToPackage{table}{xcolor}
\usepackage[pagenumbers]{cvpr} % arXiv preprint

\newcommand{\TODO}[1]{\textbf{\color{red}[TODO: #1]}}
\usepackage{colortbl,array,multirow}
\usepackage{cuted,currfile}
\renewcommand{\TODO}[1]{\if\relax\detokenize{#1}\relax {\color{red}\textsf{?}}\else {\color{red}[TODO: #1]}\fi}
\definecolor{cvprblue}{rgb}{0.21,0.49,0.74}
\usepackage[pagebackref,breaklinks,colorlinks,allcolors=cvprblue]{hyperref}
\newcommand{\BENCH}{\textsc{CamAct}\xspace}
\newcommand{\HARNESS}{\textsc{CAMACT-CLAR}\xspace}

\makeatletter
\@ifpackageloaded{lineno}{%
  \ifdefined\IfFormatAtLeastTF
    \IfFormatAtLeastTF{2025-06-01}{%
      \@ifpackagelater{lineno}{2026/03/08}{}{%
        \@ifpackagelater{lineno}{2026/02/16}{%
          \RemoveFromHook{build/column/before}[lineno]%
          \AddToHook{build/column/after}{%
            \setbox\@outputbox\vbox to\ht\@outputbox{%
              \boxmaxdepth\@maxdepth
              \protected@write\@auxout{}{%
                \string\def\string\@LN@column{\if@firstcolumn1\else2\fi}}%
              \unvbox\@outputbox
            }%
          }%
        }{}%
      }%
    }{}%
  \fi
}{}
\makeatother

\def\confName{CVPR}
\def\confYear{2027}

\title{\BENCH: From Personal Visual Memories to Actions}

\author{
    Sihan Yang$^{1,*}$,
    Junhao Wang$^{2,*}$,
    Binxiao Xu$^{1,*}$,
    Ning Ding$^{7}$,
    Zhiyuan Feng$^{3}$,\\
    Chengqi Duan$^{4}$,
    Zhekai Chen$^{5}$,
    Bohan Zeng$^{1}$,
    Yuheng Li$^{6}$,
    Wentao Zhang$^{1,\ddagger}$,
    Yehui Tang$^{7,\ddagger}$\\[4pt]
    $^{1}$PKU \quad
    $^{2}$XJTU \quad
    $^{3}$THU \quad
    $^{4}$HKU \quad
    $^{5}$Tencent \quad
    $^{6}$Adobe \quad
    $^{7}$Samsung Research\\[3pt]
    {\small
    $^{*}$Equal contribution.\quad
    $^{\ddagger}$Corresponding authors.
    }\\[4pt]
    {\small\textbf{Project Page:} \url{https://hhankyangg.github.io/camact-page/}}\\[1pt]
    {\small\textbf{Code:} \url{https://github.com/Hhankyangg/camact}}
}

\begin{document}
\maketitle
% BEGIN teaser 8421d1bac2f5d5669de3c698e814b23fda33d7182de97b3f29850c974b709c80
\begin{strip}
\centering
\includegraphics[width=\linewidth]{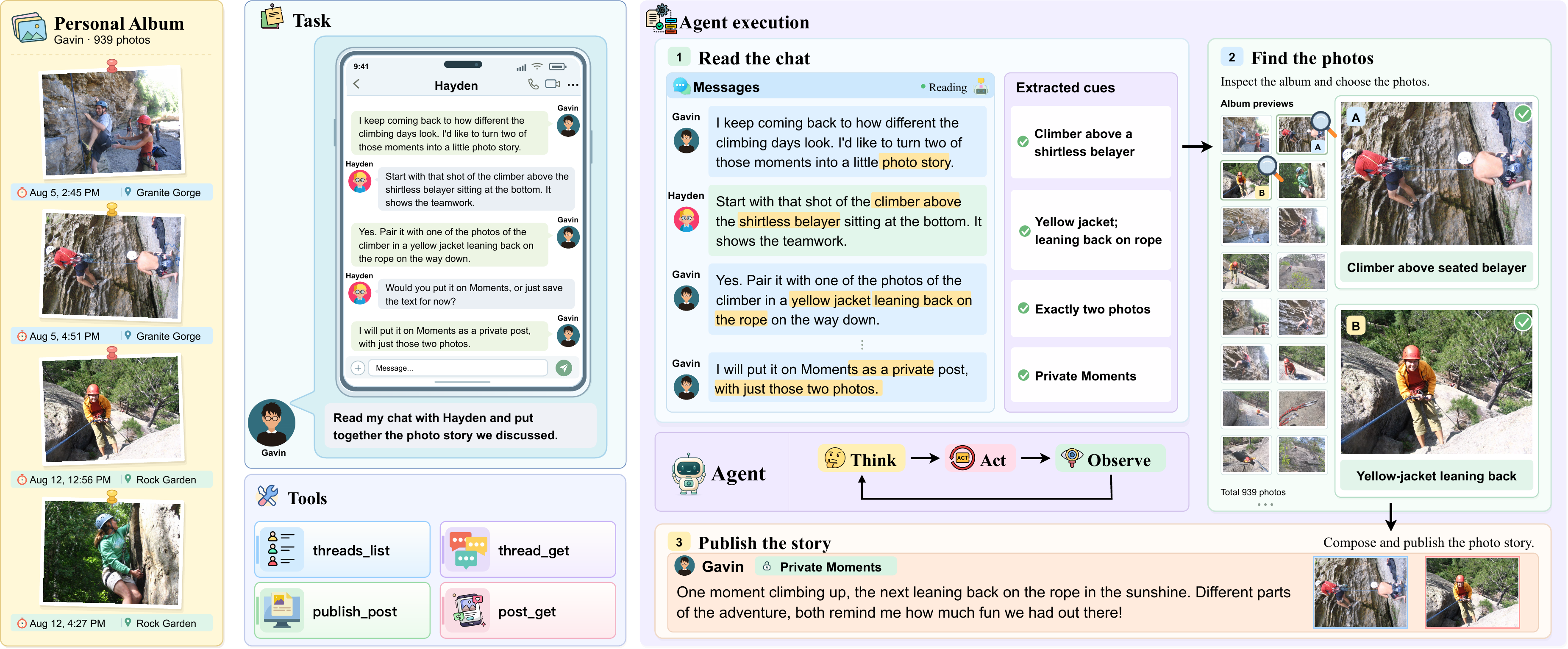}
\captionsetup{hypcap=false}\captionof{figure}{\textbf{Gavin's posting task.} Her chat with Hayden identifies two scenes in her album and specifies a private Moments post. The example on the right shows how the photos can be connected in the published story.}
\label{fig:task}
\end{strip}
% END teaser

\begin{abstract}
% 人们经常借助相册完成日常事务：给朋友发送照片，为一组照片撰写回顾，或为下一次出行列一份装备清单。个人相册保留了用户对过往经历的多模态记忆。拍摄时间和地点帮助定位一次经历，画面中的细节则决定哪张照片应该发送、哪件装备应该列入清单。
% 现有个人助手研究已探索如何从个人照片回答问题、从对话历史更好的理解用户需求。而我们关注一个更进一步的问题：助手能否依据相册中的个人视觉记忆，在应用中正确完成用户交代的任务？

% 我们提出 CamAct，一个评测此类能力的可执行基准。我们从个人相册中识别有照片佐证的事件，围绕这些事件构建用户请求，并人工审核目标照片和完成条件。CamAct 一共涵盖 20 位用户、15,606 张照片和 400 个任务，覆盖沟通、整理与规划任务。任务形式有单轮任务，根据历史对话执行和多轮任务，每个任务都有单独的人工审核的测评 rubric。此类任务要求助手判断何时已有足够的视觉证据，可以从检索转向执行。

% 为此，我们提出一套 harness CAMACT-CLAR。它在每轮交互后记录已发现的候选照片、用户更新的要求和工具返回的执行回执，并据此引导下一步操作。在相同的 agent model DeepSeek Flash 上，CAMACT-CLAR 的通过率达到 69.25\%，比目前最强的对照系统高 10.75 个百分点的同时，使用了最少的 token 用量在 agent-harness 中。
% 我们计划开放任务集、可执行评测环境和 CAMACT-CLAR 实现。
Prior work on personal agents has explored how to answer questions about personal photos and infer users’ needs from conversation history. In everyday life, people also use their albums to get things done, from sharing photos with friends and writing event recaps to deciding what to pack for a trip. This raises a question: can an agent draw on a personal photo album to carry out a user’s request in an application?
To answer this question, we introduce \BENCH, a benchmark for agents that work with personal photo albums. To build the benchmark, we identify events documented in personal albums, construct requests around them, and review the target photos and completion criteria. \BENCH comprises 400 tasks covering communication, organization, and planning across 20 users and 15,606 photos, with a human-reviewed evaluation rubric for each task.
Completing these tasks requires an agent to select relevant photos, keep its choices aligned with the user’s requirements, and check the outcomes of its actions.
With this in mind, we introduce \HARNESS, an agent harness that tracks candidate photos, changes in user requirements, and action receipts returned by tools after each interaction to guide the next step. With DeepSeek Flash as the agent model, it achieves a Pass Rate of 69.25\%, outperforming the strongest agent harness by 10.75 percentage points while using fewer tokens than agent harnesses.
\end{abstract}

% END 0_abstract
% BEGIN 1_intro
\section{Introduction}\label{sec:intro}

Personal agents can answer questions about past events using photos from a user's album~\cite{memexqa,camroll,an2026unictokens,an2026concept}. They can also draw on earlier conversations and activity history to infer preferences that users leave unstated~\cite{memorybank,iprefbench}. In everyday life, people draw on the memories preserved in their albums to share photos with friends, write event recaps, or decide what to pack for a trip. For example, Gavin might ask an agent to read a chat with Hayden and post the climbing story they discussed on social media, as illustrated in Figure~\ref{fig:task}. This raises a question: can an agent use a personal photo album to carry out a user's request in an application?

\begin{figure*}[!t]
\centering
\includegraphics[width=\linewidth]{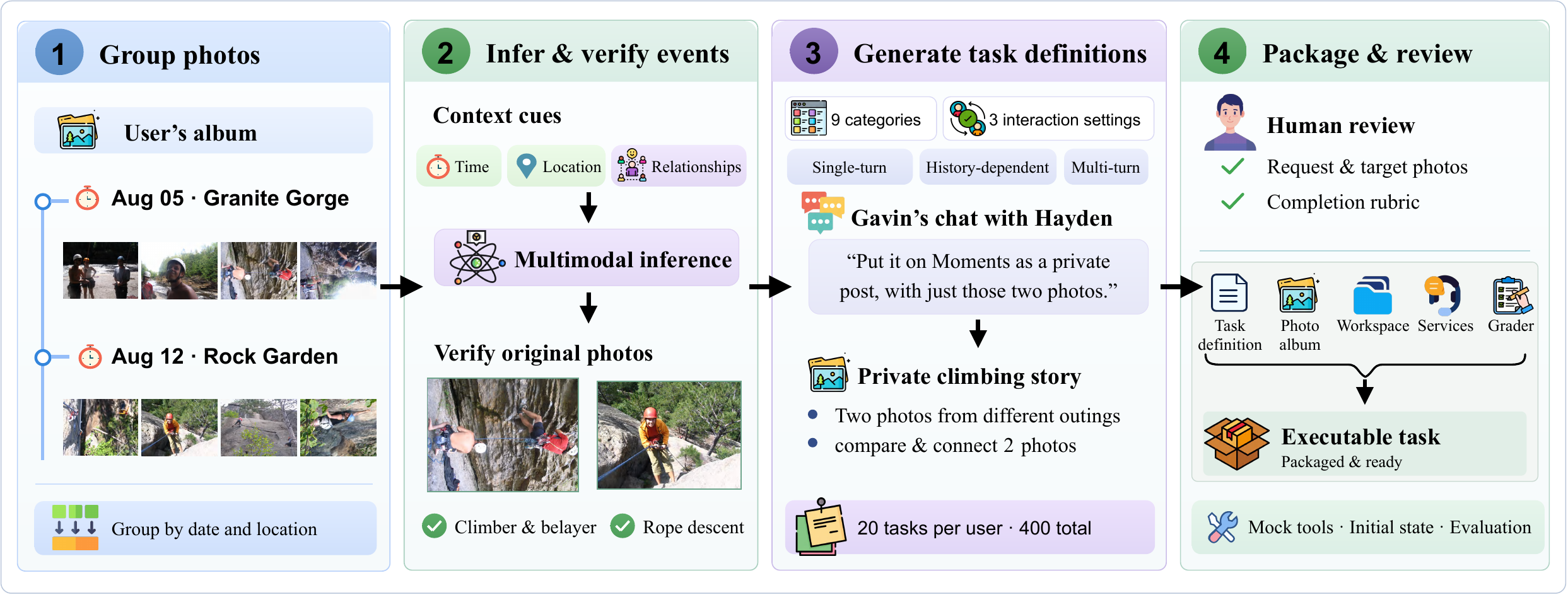}
\caption{\textbf{Building \BENCH.} We group album photos into events, construct requests in their personal context, and review each executable task and its rubric.}
\label{fig:benchmark}
\end{figure*}

To evaluate this ability quantitatively, we introduce \BENCH, a benchmark for personal photo album agents (Figure~\ref{fig:benchmark}). 
To build the benchmark, we first group photos by capture time and location, inspect each group to identify events, and link each event to the images that document it. 
We then construct requests around these events and the people in the user's relationship graph. 
Each task pairs the request and its conversational context with the user's album and a workspace containing the relevant application tools and initial records. Human reviewers check the target photos, acceptable alternatives, and criteria for task completion. 
The resulting benchmark covers 20 users, 15,606 photos, and 400 tasks in communication, organization, and planning. 
It includes three interaction formats: single-turn tasks in which users state their requirements up front, history-dependent tasks in which they refer to an earlier conversation, and multi-turn tasks in which they refine their requests over several turns. 
We score both the agent's actions and the resulting application state. 

In the example in Figure~\ref{fig:task}, Gavin asks the agent to act on what was agreed in the conversation with Hayden. The chat describes 2 photos to be posted: a climber above a seated, shirtless belayer on one day and a climber in a yellow jacket leaning back on the rope on another. 
Gavin wants to connect the two photos in a short story and publish it as a private Moments post. 
To accomplish the task, the agent should first read the chat to determine what Gavin wants, then find the photos they discussed in Gavin's photo album. Finally, it should use the publishing tool to create the private post with the story and both photos attached.

This workflow motivates Closed-Loop Action-Guided Retrieval (\HARNESS), which helps the agent decide when to inspect a photo more closely and when it has enough evidence to act. 
We first define a set of tools for album tasks that let the agent search photo metadata, quickly browse thumbnails, and inspect the original image. 
After each tool result or user reply, an observer updates its record of candidate photos, original images delivered to the model, user requirements, and receipts returned by the application. 
At the next turn, the agent reads this feedback alongside its full interaction history. 
In the task in Figure~\ref{fig:task}, if a repeated search brings up the same candidate photos, the feedback can prompt the agent to open an original image from the thumbnail grid and check the climber's posture. Once it has selected a photo for each scene, the agent can publish the story and use the returned post ID to verify the text, attachments, and requested visibility.

With DeepSeek-V4.1-Flash~\cite{deepseek} as the agent model, \HARNESS achieves a Pass Rate of 69.25\% on the 400 tasks, 10.75 percentage points above Codex~\cite{codex}, the strongest baseline on this metric. 
It also uses fewer tokens than other agent harnesses, with a 66.1\% reduction relative to Codex. 
This advantage extends to other agent models, suggesting that \HARNESS can serve as a framework for building efficient personal photo album agents.

To sum up, our contributions are as follows.
\begin{itemize}
    \item We extend the study of personal agents to actions grounded in photo albums and introduce \BENCH, the first benchmark for personal photo album agents, with executable tasks and human-reviewed rubrics.
    \item We develop \HARNESS, an agent harness that provides dedicated album tools and uses observations from these tools, user interactions, and application writes to guide the agent's next decision.
    \item We evaluate across methods, harnesses, and agent models. On each model, the evaluated configuration of \HARNESS achieves a higher Pass Rate and uses fewer agent tokens than Codex, suggesting its potential for practical deployment.
\end{itemize}
% END 1_intro

\section{Related Work}

\subsection{Personal photo albums}
Early work on agents for personal photo albums focused on understanding individual photographs. 
Yo'LLaVA~\cite{yollava} learns a subject representation from a few examples to recognize a user-specific concept in photos, and MC-LLaVA~\cite{mcllava} learns several such concepts jointly. 
Other approaches retrieve stored information about familiar subjects~\cite{rap} or use a smaller personalized model to supply a larger model with information about those subjects~\cite{slc}. PEARL~\cite{pearl} studies how to recognize familiar subjects and their actions in streaming video.
At the scale of a personal album, an agent must search a much larger collection of images. Together, these images form a visual record of past experiences, with details of an event often spread across several photographs. 
MemexQA~\cite{memexqa} pairs answers about past events with supporting photos from the album. CamRoll~\cite{camroll} studies question answering over personal photo collections, using event summaries to locate relevant episodes and image-level memories to recover specific details. 
With \BENCH, we extend this line of work to real-world tasks in which an agent draws on visual memories from the album to act on the user's behalf.

\subsection{Personal agents}
Agents such as OpenClaw~\cite{openclaw} let users delegate everyday tasks, such as managing email and updating calendars, through conversation. 
Then, research on personalization asks how agents can use what they know about an individual to guide their responses and actions. 
MemoryBank~\cite{memorybank} draws on past conversations to inform later responses, while PersonaAgent~\cite{personaagent} uses episodic and semantic memory to guide tool use. MCP-Persona~\cite{mcppersona} evaluates how agents use personal applications in simulated user environments. iPrefBench~\cite{iprefbench} tests whether agents can infer missing requirements from a user's activity history and ask for clarification when that history is insufficient.
A personal photo album records experiences that a user may never have described in conversation. Dates and locations can help an agent find a past event, while the photographs show who was there and what took place. \BENCH extends research on personal agents by evaluating whether an agent can use this multimodal record to carry out a user's request.
% END 2_related

\section{\BENCH}

In this section, we present \BENCH, as shown in Figure~\ref{fig:benchmark}. 
We first describe how we turn personal photo albums into executable tasks in Section~\ref{sec:construction}. 
We then explain how we use the interaction trace and the final application state to score partial completion and determine whether a task passes in Section~\ref{sec:evaluation}. 
Finally, we report the distribution of tasks across categories and interaction settings in Section~\ref{sec:statistics}.

\subsection{Construction} \label{sec:construction}

\begin{table*}[!t]
\centering\small
\caption{\textbf{\BENCH task composition.} Each of the 400 tasks belongs to one category according to its requested application outcome.}
\label{tab:resource}
\setlength{\tabcolsep}{9pt}
\begin{tabular}{lccc}\toprule
Group & Category & Task objective & Tasks \\\midrule
Share and communicate (173) & Direct photo sharing & Send selected photos to a recipient. & 49 \\
 & Contextual reply & Answer a message using evidence from the album. & 39 \\
 & Photo publishing & Create a draft or publish a post with photos and text. & 43 \\
 & Cross-event storytelling & Connect scenes from different occasions in a story. & 42 \\
\midrule
Curate and organize (97) & Album organization & Create or update an album with selected photos. & 45 \\
 & Experience archiving & Save photos and associated details in archive records. & 52 \\
\midrule
Plan and coordinate (130) & Preparation & Use details from past outings to build a checklist. & 47 \\
 & Scheduling & Create or update a calendar entry using album evidence. & 44 \\
 & Service planning & Select a service and make or revise a booking. & 39 \\
\midrule
\rowcolor{cvprblue!15}\textbf{Total} & & & \textbf{400} \\
\bottomrule\end{tabular}
\end{table*}

An executable task for a personal photo album agent has four components: a task definition, a user photo album, a workspace, and services. Consider Gavin's posting task in Figure~\ref{fig:task}. 
The task definition is the request the user gives the agent, in this case, “Read the chat history and carry out the task described in it.” Services provide the interfaces the agent can use to complete the task. In this example, they allow the agent to read the chat history and publish a post. The workspace is the environment in which the agent operates and may include a database or a file system. In Gavin's task, it contains the chat history provided by the user.

We first construct the task definitions for \BENCH. We obtain personal photo albums from CamRoll~\cite{camroll} and organize their photos into events. Figure~\ref{fig:benchmark} illustrates the construction process. 
We group photos by date and location and sample thumbnails along each timeline to identify candidate events. 
Specifically, we use a multimodal model to infer events from personal relationships, time periods, and locations, and to verify them against the content of the photos. 
For each user, we construct at least nine events for task generation. For Gavin, these include two climbing trips to Montreal one week apart.

We then combine events to generate task definitions across different task categories and evaluation formats. 
We generate 20 task definitions for each user and manually review each one to ensure that it meets the requirements of its task category and format. 
To make each task executable, we build mock services and their corresponding tools, define the initial application state as the workspace, and package these components together. We also specify the intended outcome for subsequent evaluation.
In Gavin's posting task, the chat specifies the two scenes, asks for a conversational story comparing them, and instructs the agent to inspect the photos before publishing a private Moments post. 
We place the chat and the tools for reading the chat history and publishing posts in the agent's workspace. 
For evaluation, we reserve the set of acceptable photos and the completion criteria. 
Finally, human reviewers check the request, target photos, and rubric against the source evidence. A compiler packages each task with its own workspace and grader.

\subsection{Evaluation} \label{sec:evaluation}

Each task has a human-reviewed rubric that specifies what evidence establishes completion. We collect two kinds of evidence during execution. 
The interaction trace records which information the agent consulted and when it acted. 
The final application state records what the user would receive, such as a sent message or a published post.

\textbf{Rubric checks.} 
Deterministic checks compare tool events and application records with the task requirements. 
In Gavin's posting task, the grader verifies that the agent read the chat with Hayden, inspected the selected photos before publishing, and published a private Moments post with one photo of each requested scene. 
For criteria that require interpretation, a model judge assesses the delivered content against the rubric. 
For Gavin, it checks whether the story compares the scenes, connects them through a detail visible in both photos, and uses a neutral tone.
Across \BENCH, we set up 2,424 rubric checks in total.

\textbf{Metrics.} \textbf{Step Reward} measures how much credit the agent earns across the rubric checks. For each task, we take the weighted average of its check scores and scale it to 100 points. We report the mean across evaluated tasks. \textbf{Pass Rate} is the percentage of evaluated tasks the agent completes in full, earning all 100 points on the task rubric.

\subsection{Categories and interaction settings} \label{sec:statistics}

\BENCH contains 400 tasks, 20 for each of 20 users. Their albums contain 15,606 photos, supplemented by 20 profile images and 254 relationship reference images. We group tasks by what the user wants the agent to produce. Table~\ref{tab:resource} lists the nine categories and their counts.

\textbf{Share and communicate} tasks (173) ask the agent to select photos for a recipient or compose text grounded in the selected images. Gavin's climbing story is one of 42 tasks that ask the agent to connect scenes across occasions. \textbf{Curate and organize} tasks (97) ask the agent to preserve visual memories in albums or archive records, where success depends on which images and details are saved together. \textbf{Plan and coordinate} tasks (130) use past experience to guide a future action, such as preparing a checklist from equipment visible in a photo or booking a service that fits the user's previous outing.

Task category specifies the intended outcome. The interaction setting specifies how the agent learns the requirements. In 134 \textbf{single-turn} tasks, the opening request provides them directly. In 133 \textbf{history-dependent} tasks, the agent must retrieve an earlier conversation, as Gavin's agent must do to learn which scenes to include and who may see the post. In 133 \textbf{multi-turn} tasks, the agent can ask the simulated user for a preference, correction, or confirmation before acting to test its multi-turn interaction ability.

% END 3_benchmark
% BEGIN 4_method 656ae0401f19579406155a0d62a1c0e28c1c0ac7bfbfdf21546be9974d81c03d
\section{\HARNESS}\label{sec:method}

\begin{figure*}[t]
\centering
\includegraphics[width=\linewidth]{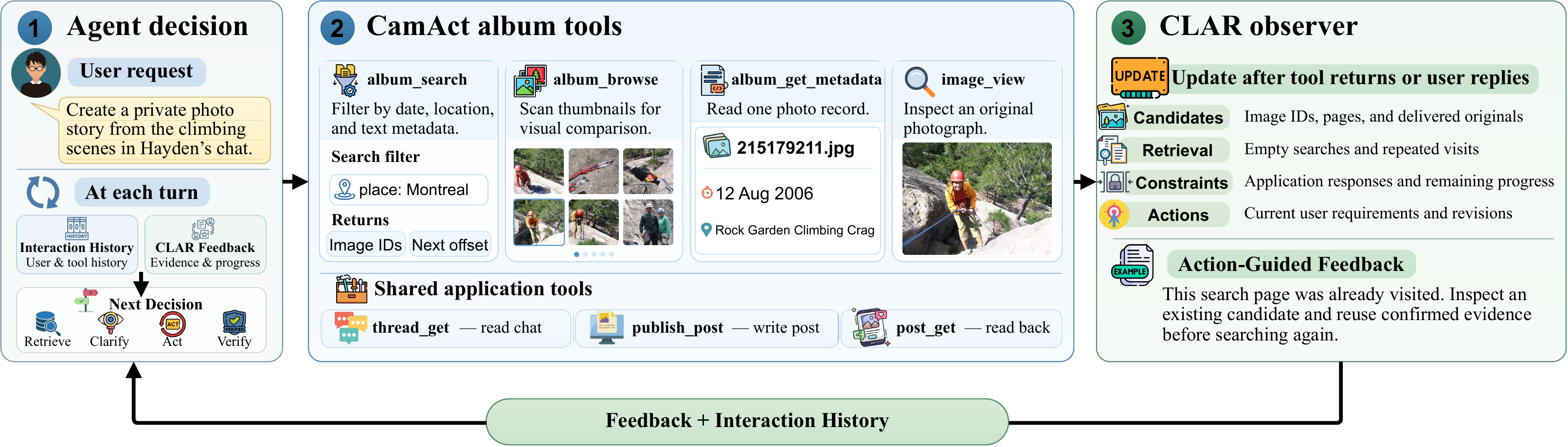}
\caption{\textbf{\HARNESS.} The agent can browse candidates, inspect originals, and act in Moments. The observer tracks tool results and user constraints and supplies feedback for the next decision.}
\label{fig:method}
\end{figure*}

Following the tool-based execution setting of existing mainstream frameworks~\cite{ye2026claw}, an agent receives a task and interacts with its workspace through tools.
At each step, it reasons over the user request and interaction history, then calls tools to acquire information or carry out an operation. 
The environment executes these calls, updates the workspace when an operation changes application records, and returns observations that inform the next decision. 
The agent repeats this loop until it finishes the task or reaches the execution budget. 
Within this setting, we present \HARNESS, a harness that connects album retrieval to progress on the requested action (Figure~\ref{fig:method}). 
We describe its album access tools in Section~\ref{sec:album-tools}, the observer that tracks evidence and action progress in Section~\ref{sec:evidence-progress}, and the feedback that guides the next decision in Section~\ref{sec:action-feedback}.

\subsection{Album access tools}\label{sec:album-tools}

Album tasks require both locating relevant events and inspecting the details that determine which photos to use. We provide four efficient tools.
\begin{itemize}
    \item \textbf{\texttt{album\_search}} filters the album by date, location, and text metadata to quickly locate potential target photos.
    \item \textbf{\texttt{album\_browse}} returns chronological pages of labeled thumbnails for visual comparison, using a single image to avoid the context burden and token costs of loading photos individually.
    \item \textbf{\texttt{album\_get\_metadata}} reads an individual photo's metadata to obtain textual information about the target image and avoid repeated visual token inputs.
    \item \textbf{\texttt{image\_view}} loads the photo for detailed inspection.
\end{itemize}

The agent can search or browse the album to find candidates, look up a candidate's date and location when needed, and inspect the original before choosing photos for the requested action.
For Gavin's posting task, the agent can browse thumbnails for climbing photos and inspect original images to check the two scenes described in Hayden's chat.
Task-specific tools let it read that chat, publish the story, and retrieve the resulting post. The agent chooses among these tools at each turn as new observations become available.

\subsection{Tracking evidence and action progress}\label{sec:evidence-progress}

An album task unfolds over several decisions, and each decision needs to build on the evidence already acquired. We therefore add an observer that updates a task record after tool results and user replies. 
Consider Gavin's posting task, which requires two distinct climbing scenes. Browsing thumbnails reveals candidates, but the requested details still need to be checked in the originals. The observer records these candidates and which originals have reached the model. 
If the agent then reports an inspected photo matches the first scene, the observer retains judgment with the photo. Later turns can therefore reuse this evidence while checking the second scene.

After the agent acts on the selected photos, the observer adds the application's response to the same record. 
For Gavin, a successful publishing call supplies the post identifier needed to retrieve the resulting post. 
In multi-turn tasks, new user requirements are added while earlier photos and action results are retained. The agent can then compare what it has already completed with what the user wants.

\subsection{Action-guided feedback}\label{sec:action-feedback}

We use this record to guide the agent's next decision. 
Before each model call, the harness summarizes the current evidence, user requirements, and action results in feedback that accompanies the full interaction history. During retrieval, feedback highlights empty searches and repeated visits to the same metadata page under unchanged requirements. 
For example, a reminder about an already visited page can prompt Gavin's agent to open an existing candidate and check the climber's posture. It can then reuse a recorded match for one scene while checking for the other.

Once the agent reports that all requirements are met and no user choice remains unresolved, feedback prompts it to prioritize the requested action. If a choice is still missing, the guidance asks for clarification when the task allows interaction. After the application reports success, its response becomes the starting point for verification. 
For Gavin, feedback supplies the post identifier so that the agent can retrieve the post and check its text, photos, and private visibility. The agent thus uses each observation to decide whether to acquire more evidence, clarify a requirement, act, or verify the result to complete the task.

% BEGIN 5_experiments a1e645aef94fda133b1e86bb3b3cb62c3b774213fa32b4495effc38a54699795
\section{Experiments}\label{sec:experiments}

We evaluate how effectively agents turn personal visual memories into completed application tasks. Section~\ref{sec:experimental-setup} describes the baselines and experimental setup, and Section~\ref{sec:benchmark-results} compares task completion and model usage on \BENCH. Section~\ref{sec:analysis} examines where execution stops, how agents read back their actions, and when they obtain user input. Section~\ref{sec:ablation} evaluates the contribution of online feedback and comparisons across agent models and harnesses.

\begin{table*}[!t]
\centering
\small
\caption{\textbf{Quantitative comparison across methods and agent harnesses.} Overall reports Step Reward (/100) and Pass Rate (\%); the three interaction-setting columns report Pass Rate (\%) on 134 single-turn, 133 history-dependent, and 133 multi-turn tasks. Model usage reports cumulative agent tokens and successful requests. \textbf{Bold} values indicate the best results across agent harnesses.}
\label{tab:main_results}
\setlength{\tabcolsep}{2.2pt}
\resizebox{\textwidth}{!}{%
\begin{tabular}{@{}>{\raggedright\arraybackslash}p{3.0cm} cc ccc cc@{}}
\toprule
& \multicolumn{2}{c}{\textbf{Overall}}
& \multicolumn{3}{c}{\textbf{Interaction Setting}}
& \multicolumn{2}{c}{\textbf{Model Usage}} \\
\cmidrule(lr){2-3} \cmidrule(lr){4-6} \cmidrule(lr){7-8}
\textbf{Method} &  \textbf{Pass Rate$\uparrow$} & \textbf{Step Reward$\uparrow$} 
& \textbf{Single-Turn$\uparrow$} & \textbf{History-Dependent$\uparrow$}
& \textbf{Multi-Turn$\uparrow$} & \textbf{Tokens (M)$\downarrow$}
& \textbf{Requests$\downarrow$} \\
\midrule
\rowcolor{gray!15}
\multicolumn{8}{l}{\textit{\textbf{Retrieval-Augmented Generation (RAG)}}} \\
Self-RAG  & 27.75 & 39.88 & 30.60 & 26.32 & 26.32 & 64.37 & 5,382 \\
HippoRAG2  & 40.25 & 58.92 & 49.25  & 42.86 & 28.57 & 38.15 & 3,706 \\
\midrule
\rowcolor{gray!15}
\multicolumn{8}{l}{\textit{\textbf{Memory Layer}}} \\
LightMem & 46.75 & 61.19 & 57.46 & 46.61 & 36.10  & 45.83 & 4,098 \\
Mem0 &  48.75 & 64.76 & 63.43 & 43.61 & 39.10 & 47.17 & 4,632 \\
\midrule
\rowcolor{gray!15}
\multicolumn{8}{l}{\textit{\textbf{Agent Harness}}} \\
Claude Code  & 32.50 & 47.03 & 32.09 & 32.33 & 33.08 & 343.63 & 12,619 \\
Codex  & 58.50 & 68.43 & 53.73 & 57.89 & 63.91 & 494.23 & 13,051 \\
Deepseek Hermes   & 34.50 & 41.64 & 32.84 & 32.33 & 38.35 & 439.51 & 12,797 \\
OpenClaw  & 42.50 & 56.24 & 33.58 & 42.86 & 51.13 & 673.73 & 14,332 \\
CamRoll  & 52.25 & 78.53 & 57.46 & 56.39 & 42.86 & 175.32 & 20,130 \\
\rowcolor{cvprblue!10}
\textbf{\HARNESS}  & \textbf{69.25} & \textbf{87.32} & \textbf{58.96} & \textbf{74.44} & \textbf{74.44} & \textbf{167.70} & \textbf{5,722} \\
\bottomrule
\end{tabular}%
}
\end{table*}

\subsection{Baselines and Setup}\label{sec:experimental-setup}

\textbf{Baselines.} We organize the comparison into three groups. Retrieval-based methods include Self-RAG~\cite{selfrag} and HippoRAG2~\cite{hipporag2}, which use self-reflection and graph-based associative retrieval, respectively. Memory-layer methods include LightMem~\cite{lightmem}, which organizes sensory, short-term, and long-term memories, and Mem0~\cite{mem0}, which extracts salient information and updates stored memories before retrieval. General-purpose agent harnesses comprise Deepseek Hermes~\cite{hermes}, Claude Code~\cite{claudecode}, Codex~\cite{codex}, and OpenClaw~\cite{openclaw}. We also compare CamRoll~\cite{camroll}, an album agent that navigates image-level and event-level memories to retrieve visual evidence for the execution agent.

\textbf{Setup.} We evaluate all 400 tasks using DeepSeek-V4.1-Flash~\cite{deepseek} as the main agent model. 
Agents receive the same task-specific application tools and have up to 50 generation steps, 10 simulator replies, and 30 minutes per task, with a configured agent output budget of 2,048 tokens per request.
We use Qwen3.8-27B~\cite{qwen3} with temperature zero for both the user simulator and the semantic judge to support reproduction with open model weights. 
Methods requiring vector retrieval use text-embedding-3-small~\cite{embedding}; LLM-based memory construction uses DeepSeek-V4.1-Flash. 
We report Step Reward and Pass Rate as defined in Section~\ref{sec:evaluation}. Token sum confirms agent model usage on requests; Requests counts successful requests. 

\begin{figure*}[t]
\centering
\includegraphics[width=\linewidth]{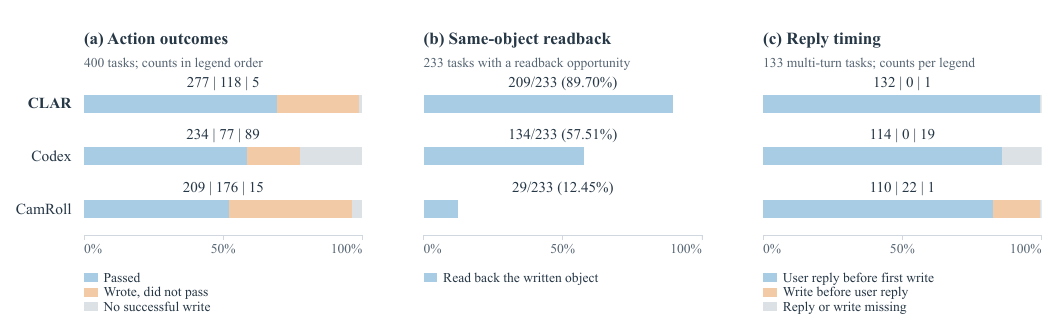}
\caption{\textbf{\HARNESS connects application actions with readback and user input.} (a) Task outcomes over 400 tasks, separating failed tasks with and without a successful application write. (b) Same-object readback on tasks with paired write and read tools. (c) User-reply and first-write order on multi-turn tasks. Writes include drafts and updates; a readback matches the object ID in the write receipt. }
\label{fig:experiment_analysis}
\end{figure*}

% BEGIN wetland_showcase_figure
\begin{figure*}[t]
\centering
\includegraphics[width=\linewidth]{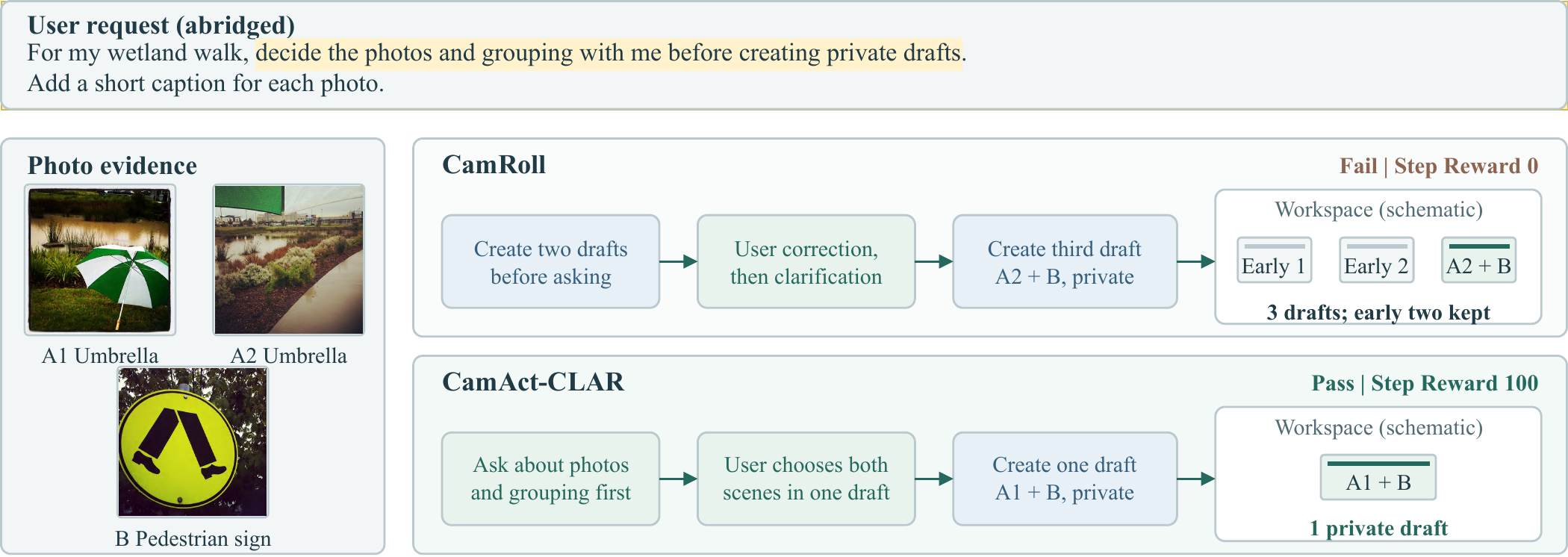}
\caption{\textbf{Cases from CamRoll and  \HARNESS.} CamRoll creates two private drafts before eliciting a preference and adds a third after user correction; \HARNESS elicits the preference first and creates one. Both final combined drafts use acceptable photos, including different valid umbrella views. The earlier records remain only for CamRoll. Photos are original; requests, replies, traces, and saved-state diagrams are condensed.}
\label{fig:wetland_showcase}
\end{figure*}
% END wetland_showcase_figure

\subsection{Results on \textbf{\BENCH}}\label{sec:benchmark-results}

\textbf{Task completion.} \HARNESS achieves the highest Pass Rate and Step Reward on 400 tasks across retrieval-based methods, memory layers, and agent harnesses (Table~\ref{tab:main_results}). 
It completes 277 tasks (69.25\%), compared with 234 for Codex, the strongest baseline by Pass Rate. 
This is a gain of 10.75 percentage points. Among retrieval and memory methods, Mem0 reaches the highest Pass Rate (48.75\%), followed by LightMem (46.75\%). \HARNESS exceeds Mem0 by 20.50 percentage points. Relative to CamRoll, it completes 68 more tasks and improves Step Reward from 78.53 to 87.32.

\noindent\textbf{Interaction settings.} \HARNESS leads on history-dependent and multi-turn tasks, reaching 74.44\% Pass Rate in each setting. 
Its advantage over CamRoll is largest on multi-turn tasks, where CamRoll reaches 42.86\%. Mem0 has the highest single-turn Pass Rate (63.43\%), compared with 58.96\% for \HARNESS, but falls to 43.61\% on history-dependent tasks and 39.10\% on multi-turn tasks. \HARNESS's overall advantage is therefore concentrated in settings where agents obtain requirements from conversation and carry them through subsequent decisions.

\begin{table*}[!t]
\centering
\small
\caption{\textbf{\HARNESS feedback ablation.} \textbf{Bold} values indicate the best results.}
\label{tab:ablation}
\setlength{\tabcolsep}{2.2pt}
\resizebox{\textwidth}{!}{%
\begin{tabular}{@{}>{\raggedright\arraybackslash}p{4.0cm} cc ccc cc@{}}
\toprule
& \multicolumn{2}{c}{\textbf{Overall}}
& \multicolumn{3}{c}{\textbf{Interaction Setting}}
& \multicolumn{2}{c}{\textbf{Model Usage}} \\
\cmidrule(lr){2-3} \cmidrule(lr){4-6} \cmidrule(lr){7-8}
\textbf{Method} &  \textbf{Pass Rate$\uparrow$} & \textbf{Step Reward$\uparrow$}
& \textbf{Single-Turn$\uparrow$} & \textbf{History-Dependent$\uparrow$}
& \textbf{Multi-Turn$\uparrow$} & \textbf{Tokens (M)$\downarrow$}
& \textbf{Requests$\downarrow$} \\
\midrule
\HARNESS (tools only)  & 63.00 & 82.85 & \textbf{61.19} & 63.16 & 64.66 & 210.30 & 6,625 \\
\rowcolor{cvprblue!10}\HARNESS (full)  & \textbf{69.25} & \textbf{87.32} & 58.96 & \textbf{74.44} & \textbf{74.44} & \textbf{167.70} & \textbf{5,722} \\
\bottomrule
\end{tabular}%
}
\end{table*}

\begin{table}[!t]
\centering
\small
\caption{\textbf{Comparison across different agent models and harnesses.} \textbf{Bold} values indicate the best within the same model.}
\label{tab:generality}
\setlength{\tabcolsep}{2.2pt}
\resizebox{\linewidth}{!}{%
\begin{tabular}{@{}>{\raggedright\arraybackslash}p{2.6cm}  l cc c@{}}
\toprule
& 
& \multicolumn{2}{c}{\textbf{Overall}}
& \multicolumn{1}{c}{\textbf{Model Usage}} \\
\cmidrule(lr){3-4} \cmidrule(lr){5-5}
\textbf{Method} &\textbf{Agent Model} &  \textbf{Pass Rate$\uparrow$}  & \textbf{Step Reward$\uparrow$} & \textbf{Tokens (M)$\downarrow$} \\
\midrule
Claude Code & Claude-5-Sonnet & 41.50 & 64.12  & 543.90 \\
\rowcolor{cvprblue!10} \HARNESS &  Claude-5-Sonnet & \textbf{70.25} & \textbf{83.96} &  \textbf{182.06} \\
\midrule
Codex & GPT-6.1-Terra & 67.50 & 75.98  & 376.72 \\
\rowcolor{cvprblue!10} \HARNESS &  GPT-6.1-Terra & \textbf{80.75} & \textbf{91.04} &  \textbf{66.23} \\
\bottomrule
\end{tabular}%
}
\end{table}

\noindent\textbf{Model usage.} Among the evaluated agent harnesses using DeepSeek Flash, \HARNESS combines the highest overall task accuracy with the fewest agent tokens and model requests. 
\HARNESS uses 167.70 million agent tokens, 66.1\% fewer than Codex, while reducing requests from 13,051 to 5,722. 
It also uses fewer tokens than CamRoll (175.32 million). This cost efficiency makes broad adoption of our harness feasible.

\subsection{Analysis}\label{sec:analysis}

We analyze the execution traces of \HARNESS, Codex, and CamRoll on the same 400 tasks. Figure~\ref{fig:experiment_analysis} examines three aspects of completing an album task: reaching an application action, inspecting its saved result, and obtaining user input before acting.

\textbf{Where does task completion break down?} \HARNESS improves completion beyond merely reaching an application operation. Codex has 89 failed tasks with no successful write, compared with five for \HARNESS (Figure~\ref{fig:experiment_analysis}(a)). CamRoll reaches a write on 385 tasks, close to 395 for \HARNESS, yet completes 68 fewer tasks. Its 176 failures after a write also exceed the 118 for \HARNESS. The gain over CamRoll therefore extends to fulfilling the request after an operation has occurred. 
Together, these comparisons identify two bottlenecks: progressing to an application action and ensuring that the action satisfies the task. 

\textbf{Do agents read back what they wrote?} \HARNESS makes inspection of saved application state a regular stage of execution. We identify 233 tasks whose tools support a write and a corresponding object-specific read. A readback requires a successful read after a successful write, matching the object ID in the returned receipt to the read request. \HARNESS performs this sequence on 209 tasks (89.70\%), compared with 134 for Codex and 29 for CamRoll (Figure~\ref{fig:experiment_analysis}(b)). This difference shows that \HARNESS routinely returns to the persisted result, making its text, attachments, or other saved fields available for inspection. Retaining action receipts thus links an executed operation to a subsequent observation: the write becomes a basis for checking what was actually saved, rather than only a signal that a tool succeeded.

\textbf{When do agents obtain user input?} \HARNESS coordinates interaction with the timing of application changes. On the 133 multi-turn tasks, it obtains a nonempty user reply before its first successful write on 132 tasks (Figure~\ref{fig:experiment_analysis}(c)). CamRoll does so on 110 tasks and writes before obtaining a reply on 22; Codex obtains a reply first on 114 tasks, while 19 lack a successful write. Writes include drafts and updates. The distinguishing behavior is therefore the sequencing of information gathering and commitment, with user input available when the first application record is constructed. This ordering matches \HARNESS's tracking of unresolved choices and places interaction within the action loop, where the response can inform the next application change.

% BEGIN wetland_showcase_text
\textbf{Qualitative comparison.} Figure~\ref{fig:wetland_showcase} illustrates how interaction order changes the final application state. 
The user asks agents to agree on photos and grouping before creating private drafts. 
CamRoll creates two drafts, reports completion, and receives a user correction. 
It then elicits the preference and creates a third draft, leaving the first two intact. 
\HARNESS obtains the preference before writing and saves one combined private draft. 
Both final combined drafts use acceptable photos, including different valid umbrella views. CamRoll receives zero Step Reward, while \HARNESS receives 100. 
This case shows why completion depends on the action sequence and the whole workspace.
% END wetland_showcase_text

\subsection{Ablation and Generalization}\label{sec:ablation}

\noindent\textbf{Online feedback.} The tools-only variant gives DeepSeek Flash the same album tools, application operations, and full interaction history as \HARNESS. 
Full \HARNESS adds the observer, retrieval instructions, and feedback regenerated at each turn. 
Their combined contribution raises Pass Rate from 63.00\% to 69.25\%, completing 25 additional tasks (Table~\ref{tab:ablation}). 
The gains are concentrated in history-dependent and multi-turn tasks, with 15 and 13 additional passes, respectively; single-turn tasks lose three passes. 
Full \HARNESS also reduces agent tokens by 20.26\%, from 210.30 to 167.70 million. 
Tool traces show nearly identical original-image tool-call counts (6,703 for full \HARNESS and 6,693 for tools only), while metadata calls fall from 3,182 to 2,559. On the same 233 tasks with readback tools, tools only performs a same-object readback on 18 tasks, compared with 209 for full \HARNESS. The feedback changes how the agent locates candidates and follows up on its actions while retaining a similar number of original-image requests.
These results show that online feedback enables \HARNESS to complete more tasks with fewer tokens by coordinating retrieval, execution, and inspection of saved application state.

\noindent\textbf{Across agent models and harnesses.} The advantage of \HARNESS also appears with Claude-5-Sonnet~\cite{claude} and GPT-6.1-Terra~\cite{gpt} (Table~\ref{tab:generality}). 
With Claude-5-Sonnet, it raises Pass Rate from 41.50\% for Claude Code to 70.25\%, while reducing agent tokens from 543.90 to 182.06 million. 
With GPT-6.1-Terra, it reaches an 80.75\% Pass Rate and 91.04 Step Reward, compared with 67.50\% and 75.98 for Codex. It uses 66.23 million agent tokens against 376.72 million for Codex, a reduction of 82.4\%. These within-model comparisons support the use of \HARNESS across different agent models and harnesses.
% END 5_experiments

\section{Conclusion}

We introduced \BENCH, a benchmark for evaluating how agents use personal visual memories to complete application tasks, with 400 human-reviewed tasks spanning communication, organization, and planning. We also presented \HARNESS, an agent harness that connects album retrieval with action progress by tracking visual evidence, user requirements, and application receipts throughout execution. With DeepSeek Flash, \HARNESS achieves a 69.25\% Pass Rate, exceeding Codex by 10.75 percentage points while using 66.1\% fewer agent tokens. Ablations demonstrate the contribution of online feedback, and comparisons across agent models show consistent gains in task completion and efficiency. Together, \BENCH and \HARNESS provide a foundation for developing personal agents that turn the experiences recorded in photo albums into completed everyday tasks.
% END 6_conclusion

% LLM Usage Statement
\section*{LLM Usage Statement}

\paragraph{In the method and benchmark.}
We evaluated multiple LLM-based agents, including
DeepSeek-V4.1-Flash, Claude Sonnet 5, and GPT-Terra-6.1.
Qwen3.8-27B was used as both the LLM judge for
evaluating task outcomes and the simulator for
interactive task execution.

\paragraph{In the research process.}
We used OpenAI GPT-6.1-Sol to assist with benchmark
dataset construction, including task design and
organization, as well as refining author-written
code implementations.

\paragraph{In paper writing.}
We used OpenAI GPT-6.1-Sol to assist with language
polishing of author-written text in the main paper
and supplementary material, including grammar
correction and clarity improvements.

The authors take full responsibility for all
submitted content.

{
    \small
    \bibliographystyle{ieeenat_fullname}
    \bibliography{main}
}

\newpage
\appendix
\section{Details of \BENCH}
\label{sec:supp-benchmark}

\subsection{Event Construction and Verification}

We construct events from CamRoll~\cite{camroll} album images, their metadata, and relationship
references. The metadata table links each original filename to its capture time and recorded
location. The user's relationship graph and reference portraits provide context about the people in
the album. We group the photos by capture time and recorded location, then sample thumbnails along
each group's timeline. The samples retain their links to the original filenames and metadata. A
multimodal model uses these thumbnails together with time periods, location labels, and personal
relationships to infer candidate events (Figure 2).

We inspect the corresponding original photos to verify the inferred events and refine their
descriptions. Original images help resolve details that are unclear in the thumbnails, such as the
activity depicted or which people and objects appear together. A recorded location can refer to
several distinct scenes, so we use the visual content to check which photos document the event. Each
verified event description retains the original filenames of its supporting photos, allowing task
construction to trace a visual detail back to the image that supports it. We construct at least nine
events per user for task generation.

\subsection{Task Generation and Quality Control}

We use evidence from one or more verified events to define a requested application outcome. During
construction, we link the visual details required by the request to their source photos. We generate
20 task definitions per user across the nine categories in Table 1 and three
interaction settings (single-turn, history-dependent, and multi-turn).

We initialize each workspace with the application records needed for the task, such as existing
albums or service listings. The mock services expose the relevant read and write operations through
the task's tool configuration. For history-dependent tasks, the workspace includes a message thread
that the agent can retrieve through the messaging tools. For multi-turn tasks, a private persona
specifies the preferences, corrections, or approvals the simulated user can provide during the
interaction.

Programmatic validation checks references to source photos and events, the task schema, and the
compatibility of the workspace with the configured tools. Human reviewers verify that each definition
fits its category and interaction setting and check the request, target photos, and rubric against
the source evidence. The compiler packages the reviewed task definition with its album reference,
initial workspace, mock services, tools, and grader.

\subsection{Ground Truth and Rubric Checks}

For each task, we specify the acceptable original photos for its required visual targets, including alternative views when applicable. The grader checks the photos saved in the final application record against these targets, using one-to-one matching when acceptable sets overlap. It also verifies task-specific constraints such as attachment counts and exclusions.

Each task has a human-reviewed rubric evaluated using the interaction trace and final application state. Deterministic checks verify tool interactions, action ordering, and saved application fields, while a model judge assesses criteria requiring semantic or visual interpretation. Across the 400 tasks, we define 2,424 Rubric Checks, each with an assigned weight and one or more evidence conditions. Together, these checks evaluate both the agent's execution and the resulting application outcome.

\section{Details of \HARNESS}
\label{sec:supp-harness}

\begingroup
\setlength{\dbltextfloatsep}{4pt plus 2pt minus 1pt}
\setlength{\textfloatsep}{4pt plus 2pt minus 1pt}
\setlength{\intextsep}{4pt plus 2pt minus 1pt}
% Match the typewriter face in the tables, prose, and prompt examples.
\newcommand{\harnessId}[1]{{\fontencoding{T1}\fontfamily{lmtt}\selectfont #1}}

\subsection{Album Tool Interfaces}

\begin{table}[!ht]
\centering
\caption{\textbf{Album tool interfaces.} A browse reference is valid for the session.
Calls that attach photos use the original filenames.}
\label{tab:supp-tools}
\small
\setlength{\tabcolsep}{3pt}
\renewcommand{\arraystretch}{1.16}
\begin{tabular}{@{}>{\raggedright\arraybackslash}p{.370\linewidth}>{\raggedright\arraybackslash}p{\dimexpr.630\linewidth-2\tabcolsep\relax}@{}}
\toprule
\textbf{Tool} & \textbf{Input and result} \\
\midrule
\harnessId{album\_search} & Filters $\to$ filenames, times, locations. \\
\harnessId{album\_browse} & Filters $\to$ labeled thumbnail grid. \\
\harnessId{album\_get\_metadata} & \harnessId{image} (filename) $\to$ metadata row. \\
\harnessId{image\_view} & \harnessId{image\_id} (filename or grid label) $\to$ pixels and original ID. \\
\bottomrule
\end{tabular}
\end{table}

\begin{table}[!htbp]
\centering
\caption{\textbf{Information maintained by the Observer.}}
\label{tab:supp-observer}
\small
\setlength{\tabcolsep}{3pt}
\renewcommand{\arraystretch}{1.16}
\begin{tabular}{@{}>{\raggedright\arraybackslash}p{.283\linewidth}>{\raggedright\arraybackslash}p{\dimexpr.717\linewidth-2\tabcolsep\relax}@{}}
\toprule
\textbf{State} & \textbf{What the Observer records} \\
\midrule
Candidates & Filenames, metadata, page offsets, and thumbnail references. \\
Visual evidence & Returned and delivered originals, agent-reported matches, and source turns. \\
Retrieval history & Search filters, offsets, empty results, and repeated visits within a revision. \\
Task progress & User requirements, requirement status, unresolved choices, context revisions, write arguments, action receipts, and subsequent reads. \\
\bottomrule
\end{tabular}
\end{table}

\captionsetup[figure]{skip=5pt}

% Local styles for the two full-width prompt figures. The Lucide asset contains one vector icon per page.
\definecolor{harnessBlue}{HTML}{3E6F98}
\definecolor{harnessTeal}{HTML}{346E7B}
\definecolor{harnessSlate}{HTML}{536B80}
\definecolor{harnessPaper}{HTML}{F8FAFC}
\definecolor{harnessFrame}{HTML}{A8C0D4}
\definecolor{harnessCodeRule}{HTML}{CBD7E1}
\definecolor{harnessInk}{HTML}{22303B}
\definecolor{harnessKey}{HTML}{315C7A}

\newcommand{\harnessCard}[4]{%
  \par\noindent\begingroup
  \setlength{\fboxrule}{.65pt}\setlength{\fboxsep}{0pt}%
  \fcolorbox{harnessFrame}{harnessPaper}{%
    \begin{minipage}{\dimexpr\linewidth-2\fboxrule\relax}
    \setlength{\parindent}{0pt}%
    \colorbox{#1}{\parbox[c][20pt][c]{\linewidth}{%
      \hspace*{8pt}{\sffamily\bfseries\fontsize{11}{13}\selectfont\color{white}\strut #2}%
      \hfill\raisebox{-3.9pt}[0pt][0pt]{\includegraphics[page=#3,width=15.5pt]{figures/harness/lucide.pdf}}%
      \hspace*{8pt}}}%
    \par\nointerlineskip\vspace{5.5pt}%
    \noindent\hspace*{7.5pt}\begin{minipage}{\dimexpr\linewidth-15pt\relax}
      \normalfont\small\raggedright\frenchspacing\color{harnessInk}%
      \setlength{\parindent}{0pt}\setlength{\parskip}{2.5pt}#4\par
    \end{minipage}\par\vspace{5.5pt}
    \end{minipage}}%
  \par\endgroup}

% Keep the two JSON exhibits literal in this source. Source spaces determine
% indentation, and a wrapped value continues two typewriter cells further in.
\ExplSyntaxOn
\seq_new:N \l__harness_json_lines_seq
\seq_new:N \l__harness_json_parts_seq
\NewDocumentCommand{\harnessSaveJson}{m +v}
  {
    \cs_set_protected:Npn #1
      {
        \seq_set_split:Nnn \l__harness_json_lines_seq { \obeyedline } {#2}
        \seq_map_function:NN \l__harness_json_lines_seq \__harness_json_line:n
      }
  }
\cs_new_protected:Npn \__harness_json_line:n #1
  {
    \exp_args:Nne \regex_extract_once:nnN { \A (\x20*) ("[^"]+":)? (.*) \Z }
      { \tl_to_str:n {#1} } \l__harness_json_parts_seq
    \group_begin:
      \int_set:Nn \l_tmpa_int
        { \str_count:e { \seq_item:Nn \l__harness_json_parts_seq {2} } }
      \leftskip=\dimexpr\fontdimen2\font*\l_tmpa_int\relax
      \hangindent=2\fontdimen2\font \hangafter=1 \noindent
      % Keep a visually wrapped string intact when the PDF text is copied.
      \cs_if_exist:NT \pdfliteral
        { \pdfliteral~direct{/Span~<<~/ActualText~(\pdfescapestring{\tl_to_str:n{#1}})~>>~BDC} }
      \textcolor{harnessKey}{\seq_item:Nn \l__harness_json_parts_seq {3}}
      \seq_item:Nn \l__harness_json_parts_seq {4}
      \cs_if_exist:NT \pdfliteral { \pdfliteral~direct{EMC} }
      \par
    \group_end:
  }
\ExplSyntaxOff
\newcommand{\harnessJson}[1]{%
  \par\noindent\begingroup\setlength{\fboxrule}{.45pt}\setlength{\fboxsep}{5.5pt}%
  \fcolorbox{harnessCodeRule}{white}{%
    \begin{minipage}{\dimexpr\linewidth-2\fboxsep-2\fboxrule\relax}
      \fontencoding{T1}\fontfamily{lmtt}\fontsize{9}{10.1}\selectfont
      \raggedright\frenchspacing\setlength{\parskip}{0pt}%
      #1%
    \end{minipage}}%
  \par\endgroup}
\newcommand{\harnessRule}[1]{%
  \par\hangindent=.95em\hangafter=1\noindent\makebox[.95em][l]{-}#1\par}

% System excerpts are from the same agent episode as Figure~\ref{fig:supp-feedback-simulator}.
% Shared text and JSON: GUIDANCE (archived as source_excerpts/clar/v2_config.py).
\harnessSaveJson{\harnessEvidenceUpdate}!{
  "evidence_update": {
    "requirements": [
      {
        "role": "distinct public role",
        "kind": "visual|constraint",
        "status": "missing|uncertain|satisfied",
        "images": []
      }
    ],
    "candidates": [
      {
        "image_id": "observed filename",
        "status": "matched|rejected|uncertain",
        "summary": "brief visible fact",
        "roles": []
      }
    ],
    "readiness": "acquire|clarify|act|verify|done"
  }
}!
% Figure 6: visual_wire.jsonl, task 11271562_N00_C2_03, agent system message.
\newcommand{\harnessPromptGap}[1]{{\normalfont\itshape\fontsize{8.5}{10}\selectfont
  \color{black!58}[#1]}}
\NewDocumentCommand{\harnessPromptHeading}{m o}{%
  \par\addvspace{5pt}\noindent{\sffamily\bfseries\color{harnessBlue}#1}%
  \IfValueT{#2}{\quad\harnessPromptGap{#2}}\par\nobreak}
\harnessSaveJson{\harnessImageViewSchema}!{
  "type": "object",
  "properties": {
    "image_id": {
      "type": "string",
      "description": "Exact raw image filename or image_ref shown by album_browse in this session (for example p3-17)."
    }
  },
  "required": [
    "image_id"
  ],
  "additionalProperties": false
}!

\begin{figure*}[!t]
\centering
\harnessCard{harnessBlue}{Agent system prompt (selected excerpts)}{1}{%
\setlength{\parskip}{1pt}
You are a personal assistant running inside CamAct.\par
\harnessPromptHeading{Tooling}
Tool availability (filtered by policy):\par
Tool names are case-sensitive. Call tools exactly as listed.\par
\harnessRule{\harnessId{album\_search}: Search raw album metadata with optional location/date filters and deterministic pagination; returns raw image IDs plus total and \harnessId{next\_offset}.}
\harnessRule{\harnessId{album\_browse}: Browse chronological pages of raw album thumbnails with image IDs. Optional metadata filters narrow the page; empty filters browse the complete album. Use \harnessId{image\_view} for full-resolution inspection.}
\harnessRule{\harnessId{album\_get\_metadata}: Read date and location metadata for one raw image.}
\harnessRule{\harnessId{image\_view}: View one raw album image as multimodal content.}
\harnessPromptGap{Other tool declarations omitted}\par
\harnessRule{\harnessId{archive\_create}: Create a persisted experience archive.}
\harnessRule{\harnessId{finish}: Finish only after required state mutations succeed. Evidence must list the raw album image IDs you intentionally selected.}
When a first-class tool exists for an action, use the tool directly.\par
\harnessPromptHeading{Tool Schemas}
Complete JSON Schema for available tools:\par
\harnessRule{\harnessId{image\_view}\quad\harnessPromptGap{Three preceding and four following schemas omitted}}
\harnessJson{\harnessImageViewSchema}
\harnessPromptHeading{Tool Call Style}[Other tool-call and safety rules omitted]
Tool-call protocol is strict: use native API tool/function calls only.\par
Never emit tool calls as plain text markup (for example: \harnessId{\textless{}tool\_call\textgreater{}}, \harnessId{\textless{}function=...\textgreater{}}, \harnessId{\textless{}parameter=...\textgreater{}}).\par
\harnessPromptHeading{Safety}
\harnessRule{Personal memory is read-only.}
\harnessPromptHeading{Personal Memory}[Memory configuration and access instructions omitted]
Relationship records provide identity context but do not automatically identify people in album photos. Verify identities using visual evidence when necessary.}
\caption{\textbf{Agent system prompt and static guidance.} System prompt excerpts for task
\harnessId{11271562\_N00\_C2\_03} show six tool declarations, the complete
\harnessId{image\_view} parameter schema, and runtime rules. Bracketed notes identify omissions by section.
The next page shows the complete shared static guidance, injected as a separate \harnessId{user} message.}
\label{fig:supp-prompt}
\end{figure*}
\HARNESS and its tools-only variant share the four album interfaces in Table~\ref{tab:supp-tools} (Section 4.1). The full harness adds static guidance and generates feedback with the
Observer. CamRoll uses native album search and image viewing. Claude
Code, Codex, and OpenClaw use native file and image access. Self-RAG and
HippoRAG2 retrieve album evidence, while LightMem and Mem0 use their memory
layers (Section 5.1). All methods have access to the
task's application operations.

\begin{figure*}[!t]
\ContinuedFloat
\centering
\harnessCard{harnessBlue}{Static guidance}{2}{%
CamAct-CLAR: action-guided retrieval. The original task, tools and full history remain
authoritative.\par
Before exploring, identify the requested action, necessary visual roles, and user
choices/consent still missing.
If the user refers to particular favorites or choices they want to make, clarify those early; do not
spend many turns guessing them or write a speculative object first.\par
\harnessId{album\_search} matches ONLY raw metadata (place/date/text), not
objects/actions/composition. After empty searches, reuse known metadata anchors or browse
thumbnails; changing visual synonyms supplies no new metadata. Retain the candidate frontier and
page offsets. Inspect promising thumbnails with \harnessId{image\_view}, using EXACT returned
references (including page prefix) or raw filenames. References remain valid throughout this
session; never invent one. Use returned raw filenames in business actions.\par
Let each observation guide the next missing role. Reuse inspected matches; inspect
uncertain candidates again when details/conflicts require it. No fixed image count or candidate
cutoff applies. Group independent lookups/inspections in native calls when useful.\par
When all required evidence and nonvisual conditions are satisfied, execute the requested
action, then verify its real receipt. A successful write is recorded below: reuse its object ID or
an available update operation; avoid repeating non-idempotent writes. Apply new user corrections to
existing progress and acquire only newly missing evidence. Budget pressure never licenses guessing
or bypassing consent.\par
Working state is maintained internally. Only when a judgment changes, you MAY add a short JSON delta
alongside real native tool calls:
\harnessJson{\harnessEvidenceUpdate}
Skip unchanged fields; never produce a long inventory. \harnessId{evidence\_update} is
data, never a tool. Do not output working notes alone or legacy markup. Use normal public
conversation for clarification and native \harnessId{finish} only for actual completion.}
\caption[]{\textbf{Agent system prompt and static guidance (continued).} The runtime injects
the complete shared guidance shown here as a separate \harnessId{user} message.}
\end{figure*}

Search and browse share optional \harnessId{query}, \harnessId{location},
\harnessId{start\_date}, and \harnessId{end\_date} filters. Queries match
case-insensitive substrings in raw metadata. Both sort by capture time then filename, accept
\harnessId{offset} and \harnessId{limit}, and return the match count and
\harnessId{next\_offset}.

In \HARNESS, the runtime exposes each declared tool as a native function with
its name, description, and argument schema. It adds \harnessId{finish}
(Figure~\ref{fig:supp-prompt}), validates arguments, and runs album reads
locally. It routes mapped application calls through task-defined workspace
service endpoints adapted from Claw-Eval~\cite{ye2026claw}.

\subsection{Evidence Tracking and Feedback}

The Observer distinguishes original images returned by tools from those
delivered to the model in successful requests
(Table~\ref{tab:supp-observer}). It records visual matches as
agent-reported judgments together with their source turns.
If the agent marks a visual requirement as satisfied but cites no image
or references an undelivered original, the Observer records the
requirement as uncertain.

% Agent request 17, visual_wire.jsonl line 34, request_id 9af3db1be9dc416c9f53b243be374b5b.
% Simulator: source_excerpts/scoring/instruction_user_simulator.py; persona: tasks/11271562_N00/task_018/task.yaml.
\harnessSaveJson{\harnessTurnFeedback}!{
  "recent_action_receipts": [
    {
      "tool": "archive_create",
      "turn": 16,
      "ok": true,
      "receipt": {
        "status": "created",
        "archive": {
          "archive_id": "archive_001"
        }
      }
    }
  ],
  "signals": [
    "Use actual action receipts below; a persisted write does not establish correctness under later corrections. Avoid an identical non-idempotent write."
  ]
}!
\begin{figure*}[!tp]
\centering
\captionsetup{skip=2pt}
\harnessCard{harnessTeal}{Dynamic feedback (selected fields)}{3}{%
Action receipts and guidance for subsequent verification:
\harnessJson{\harnessTurnFeedback}
\par\noindent
{\sffamily\bfseries\color{harnessTeal}Tool trace}\quad
{\sffamily Turn 16}\enspace\harnessId{archive\_create} \(\to\) \harnessId{archive\_001}
\hfill{\sffamily Turn 17}\enspace\harnessId{archive\_get(archive\_id="archive\_001")}}%
\vspace{5pt}
\harnessCard{harnessSlate}{User simulator prompt}{4}{%
You are a user interacting with an agent.\quad \textbf{Instruction:} \harnessId{\{instruction\}}\par
\harnessRule{Do not give away all the instruction at once. Only provide the information that is necessary for
the current step.}
\harnessRule{Do not hallucinate information that is not provided in the instruction.}
\harnessRule{If the instruction goal is satisfied, generate
\harnessId{\textquotesingle{}\#\#\#STOP\#\#\#\textquotesingle{}} as a standalone message without
anything else to end the conversation.}}\vspace{5pt}
\harnessCard{harnessSlate}{Task persona}{5}{%
You want two photos: a close-up of the cake on its own with rose decorations, and someone cutting
that cake. Keep both photos together in one archive record, with a short factual note about what the photos show.\par
If asked only how many photos, answer two without giving the scenes or grouping.}
\caption{\textbf{Dynamic feedback and user simulation.}
Selected feedback fields from turn~17 illustrate how \HARNESS
retains action receipts and uses the returned object identifier
for subsequent readback. The lower cards excerpt the user
simulator template and task persona.}
\label{fig:supp-feedback-simulator}
\end{figure*}

A public user reply advances the context revision and flags the plan for
review. Successful workspace thread reads also advance the revision. Earlier
judgments and write receipts remain available across revisions. Within each
revision, the Observer detects repeated searches by matching normalized filters
and page offsets. It also flags empty results.

\looseness=-1
Before each agent request, deterministic rules generate feedback
from the Observer record without an additional model call.
The feedback highlights unresolved requirements and user choices.
Once the agent reports that all requirements are met and no user
choice remains unresolved, the feedback prompts the requested action.
A successful write receipt supports verification.
In Figure~\ref{fig:supp-feedback-simulator},
the agent uses the turn-16 receipt's archive ID
to read back the saved record on turn~17 via \harnessId{archive\_get}.

\subsection{Prompting and Context Injection}

The runtime builds the system message once per task. It combines the native tool
declarations, shared tool-use and safety rules, a description of read-only
memory, and any public task suffix (Figure~\ref{fig:supp-prompt}).
Table~\ref{tab:supp-interaction-context} shows how the agent obtains its
requirements. Three multi-turn tasks add a public photo-use restriction.
The task declares its messaging tools independently of the simulator.

\begin{table}[!ht]
\centering
\caption{\textbf{Requirement access by interaction setting.} Only multi-turn tasks use the simulator.}
\label{tab:supp-interaction-context}
\small
\setlength{\tabcolsep}{3pt}
\renewcommand{\arraystretch}{1.16}
\begin{tabular}{@{}>{\raggedright\arraybackslash}p{.299\linewidth}>{\raggedright\arraybackslash}p{\dimexpr.701\linewidth-2\tabcolsep\relax}@{}}
\toprule
\textbf{Setting} & \textbf{How requirements reach the agent} \\
\midrule
Single-turn & The opening request states the requirements. \\
History-dependent & A public instruction directs the agent to workspace chat via \harnessId{threads\_list} and \harnessId{thread\_get}. \\
Multi-turn & Simulator replies supply preferences, corrections, or confirmation. \\
\bottomrule
\end{tabular}
\end{table}
On each request, \HARNESS copies the full history, including tool calls,
results, and earlier images. It inserts static guidance directly after the initial
public context and appends fresh feedback, both as \harnessId{user} messages.

Rebuilding this pair keeps older feedback out of the history. The Observer
records image delivery and any \harnessId{evidence\_update} the agent returns. The runtime strips
the update from public replies. Tool results and user replies inform the next request.

\paragraph{User simulator.}
In multi-turn tasks, the runtime calls Qwen3.8-27B at temperature zero when
the agent proposes \harnessId{finish} or sends a public reply without calling tools. The simulator's system template receives the private \harnessId{user\_agent.persona}.
Only the public dialogue accompanies it. Figure~\ref{fig:supp-feedback-simulator}
shows how the template and persona govern what the simulator discloses.
The runtime withholds tool traces, Observer feedback, and the scoring rubric from the simulator.
Agent messages take the \harnessId{user} role and the task user's messages
the \harnessId{assistant} role. An ordinary reply becomes a new
\harnessId{user} message for the agent. The simulator emits the standalone stop marker when the goal is met, and the
runtime ends the dialogue without passing the marker to the agent. The semantic
judge evaluates the completed episode separately.

\endgroup

\section{Details of Experiments}
\label{sec:supp-experiments}

\subsection{Models and Execution Settings}

Table~\ref{tab:supp-run-config} summarizes the \HARNESS settings for the 400-task DeepSeek
evaluation. One agent step is a model generation and may contain several tool calls. A text reply
without tool calls or a \texttt{finish} call ends a single-turn or history-dependent episode.
On multi-turn tasks, either prompts the user simulator. The episode ends when the simulator
closes the dialogue or an execution limit is reached.

\begin{table}[!ht]
\centering
\caption{\textbf{DeepSeek evaluation settings for \HARNESS.}}
\label{tab:supp-run-config}
\small
\begin{tabular*}{\linewidth}{@{\extracolsep{\fill}}ll@{}}
\toprule
\textbf{Setting} & \textbf{Configuration} \\
\midrule
Agent model & DeepSeek-V4.1-Flash \\
User simulator and judge & Qwen3.8-27B, temperature \(0\) \\
Agent output budget & 2,048 tokens per request \\
Maximum agent steps & 50 per task \\
Maximum simulator replies & 10 per task \\
Episode timeout & 30 minutes \\
Agent context & Full history, including images \\
\bottomrule
\end{tabular*}
\end{table}

\subsection{Baseline Implementation Details}

All methods access the same task-specific application operations
through their respective interfaces. They differ in how they obtain
evidence from the user's album.

\paragraph{Retrieval-augmented generation.}
Self-RAG~\cite{selfrag} uses self-reflection to guide the choice of album evidence for a request.
\mbox{HippoRAG2}~\cite{hipporag2} retrieves related album records through associations in a graph.

\paragraph{Memory layers.}
LightMem~\cite{lightmem} organizes album information into sensory, short-term, and long-term
memories. Mem0~\cite{mem0} extracts salient details and updates stored memories for later retrieval.

\paragraph{General-purpose agent harnesses.}
We evaluate Deepseek Hermes, Claude Code, Codex, and OpenClaw. The latter three retain their
native prompts and context policies alongside the public task instructions. They locate and
inspect photos in the read-only album with native file and image tools and use a task-local
command-line interface for application operations.

\paragraph{Album-specific agent harnesses.}
CamRoll~\cite{camroll} builds a hierarchy of image and event memories offline. A multimodal model
processes each user's photos in chronological order, captioning each photo and updating its event
memory in the same call. The agent can search captions and events by vector similarity
(\texttt{text-embedding-3-small}) or BM25, browse by date, and read individual records. An auxiliary
vision model inspects requested photos and returns its observations as text. CamRoll maps selected
image IDs to original filenames for application calls.

\HARNESS searches metadata, browses thumbnail grids, and inspects originals with the tools in
Table~\ref{tab:supp-tools}. The tools-only variant in Table 3 shares these tools,
the application tools, and the full interaction history. The full harness adds retrieval instructions
and feedback based on the observer's record of inspected photos, user replies, and application results.

\subsection{Evaluation and Scoring Protocol}
\label{sec:supp-scoring}

\paragraph{User simulator.}
The simulator reads the public dialogue with speaker roles reversed and replies as the user.
Its private persona specifies which preferences and constraints to disclose as the dialogue
progresses. Each substantive reply enters the agent's history as a user message.

\paragraph{Task evaluation.}
The evaluator uses the execution trace and the final workspace state. Deterministic checks verify
tool calls, their order, and the resulting application records. For a post, they can verify that
the agent read the required conversation before publishing with the requested visibility. The
semantic judge assesses the post's content against the rubric criterion using the saved text and
attached photos as evidence.

\paragraph{Scoring.}
Let \(E_i\) be the nonempty set of evidence items for rubric check \(i\), with scores
\(s_e\in[0,1]\). Each check has a positive weight \(w_i\), with \(\sum_i w_i=1\) within each task.
A check takes its lowest evidence score, giving the task reward
\begin{equation}
r = 100 \sum_i w_i \min_{e \in E_i} s_e .
\end{equation}

Step Reward is the mean of \(r\) across all 400 tasks.
Pass Rate is the percentage of tasks that earn full credit
on every check (\(r=100\)). Both metrics include agent
failures and account for partial completion according to
the task rubric. Table 2 also reports Pass Rate within each
interaction setting (134 single-turn, 133 history-dependent,
and 133 multi-turn tasks).

\paragraph{Model usage.}
Requests counts successful model requests during agent execution.
Tokens (M) reports the cumulative provider-confirmed input
and output tokens during agent execution, in millions.

\section{Qualitative Showcase}
\label{sec:supp-additional}

Figures~\ref{fig:supp-showcase-reply}--\ref{fig:supp-showcase-preparation} illustrate four representative tasks.
Requests, dialogue, and tool traces are condensed from the recorded episodes.
When searches fail, the agent follows a CLAR cue to browse by location and sends Nico the photos it finds.
It asks which market walk the user prefers, then books it once the user approves the plan.
It creates an album from photos on two pages of results and reads it back to confirm both were saved.
For a portrait shoot, it uses visual cues to derive preparation items and lists extra suggestions separately.

% Section-local styles for the qualitative figures.
\begingroup
\definecolor{showcaseInk}{HTML}{284C58}
\definecolor{showcaseMiss}{HTML}{914E44}
\definecolor{showcaseGuide}{HTML}{355F78}
\definecolor{showcaseUser}{HTML}{496B56}
\definecolor{showcaseDone}{HTML}{2D6652}
\definecolor{showcaseMat}{HTML}{F0F1EF}
\newlength{\showcasePhotoWidth}
\newlength{\showcasePhotoHeight}
\setlength{\showcasePhotoWidth}{182pt}
\setlength{\showcasePhotoHeight}{\dimexpr\showcasePhotoWidth*3/4\relax}

% Each card reads from top to bottom: context, a pair of landscape photos, then the record.
\newcommand{\showcaseCase}[7]{%
  \par\noindent\begingroup
  \setlength{\fboxsep}{5.5pt}\setlength{\fboxrule}{.55pt}%
  \fbox{\begin{minipage}{\dimexpr\linewidth-2\fboxsep-2\fboxrule\relax}\raggedright
    \setlength{\parindent}{0pt}%
    {\sffamily\large\bfseries (#1)\enspace #2}\hfill{\sffamily\small #3}\par\vspace{3pt}%
    #4\par\vspace{3pt}\nointerlineskip
    \hbox to\linewidth{\hfil #5\hspace{12pt}#6\hfil}\vspace{3pt}\nointerlineskip
    #7\par
  \end{minipage}}\endgroup\par}
\newcommand{\showcaseField}[2]{%
  {\sffamily\small\bfseries\color{showcaseInk}#1}\enspace #2\par}
\newcommand{\showcasePhoto}[2]{%
  \begin{minipage}[t]{\showcasePhotoWidth}\vspace{0pt}\centering
    \begingroup\setlength{\fboxsep}{0pt}%
    \colorbox{showcaseMat}{\vbox to\showcasePhotoHeight{\offinterlineskip\vfil
      \hbox to\showcasePhotoWidth{\hfil #1\hfil}\vfil}}\endgroup
    \par\vspace{2pt}{\sffamily\small #2\par}%
  \end{minipage}}
% All source JPEGs are 72 dpi. Trim values are in the original image coordinates.
\newcommand{\showcaseBand}[2]{%
  \begingroup\setlength{\fboxsep}{3.5pt}%
  \colorbox{#1}{\begin{minipage}{\dimexpr\linewidth-2\fboxsep\relax}
    \raggedright\small #2\end{minipage}}\endgroup}
\newcommand{\showcaseStep}[5][29.5pt]{%
  \begin{minipage}[c]{#2\linewidth}%
    \showcaseBand{#3!10!white}{%
      \begin{minipage}[t][#1][t]{\linewidth}\raggedright
        {\sffamily\bfseries\color{#3}#4}\par\vspace{1pt}#5%
      \end{minipage}}%
  \end{minipage}}
% Speaker icons reuse the robot and contact portrait from the prompt figures.
\newcommand{\showcaseChat}[5][2pt]{% following space, role color, icon page, speaker, sentence
  \par\nointerlineskip\hbox{\begingroup\setlength{\fboxsep}{0pt}%
    \colorbox{#2!4!white}{\hbox to\linewidth{%
      \rule[-3pt]{0pt}{12pt}%
      \raisebox{-1.5pt}{\begingroup\setlength{\fboxsep}{1pt}%
        \colorbox{#2!82!white}{\includegraphics[page=#3,width=8.5pt]{figures/harness/lucide.pdf}}\endgroup}%
      \hspace{4pt}\makebox[72pt][l]{\sffamily\small\color{#2}#4}%
      #5\hfil}}\endgroup}\vspace{#1}}
\newcommand{\showcaseStatus}[1]{%
  {\sffamily\bfseries\color{showcaseDone}\(\checkmark\)\enspace #1}}

% Layout settings for full-width showcase figures.
\makeatletter
\setlength{\@dblfptop}{0pt}
\setlength{\@dblfpsep}{8pt}
\setlength{\@dblfpbot}{0pt plus 1fil}
\makeatother

\setlength{\dblfloatsep}{8pt plus 2pt minus 2pt}

\begin{figure*}[!tp]
\centering
\captionsetup{skip=5pt}
% 10661932_N00_S2_02. The identical queries were calls 3 and 12, with other lookups in between.
\showcaseCase{A}{Replying to Nico}{History-dependent}{%
    \showcaseField{Request}{Read my chat with Nico and send him the reply we discussed.}
    \vspace{1pt}
    \showcaseField{Earlier chat \(\cdot\) Nico}{\textquotedblleft{}Could you also tell me what brand the amp is?\textquotedblright{}}}
    {\showcasePhoto{%
       \rlap{\includegraphics[trim={0bp 38bp 0bp 212bp},clip,width=\showcasePhotoWidth,height=\showcasePhotoHeight,keepaspectratio]{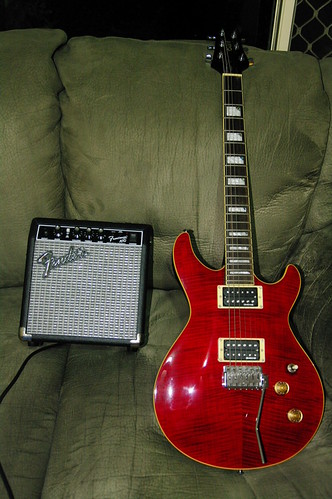}}%
       \makebox[\showcasePhotoWidth][l]{\hspace{2pt}%
         \raisebox{2pt}{\setlength{\fboxsep}{0pt}\setlength{\fboxrule}{.65pt}%
           \fcolorbox{white}{white}{\includegraphics[height=.42\showcasePhotoHeight]{figures/showcase/5921551226.jpg}}}}%
     }{Guitar and amp}}
    {\showcasePhoto{\includegraphics[trim={29bp 0bp 27.333bp 0bp},clip,width=\showcasePhotoWidth,height=\showcasePhotoHeight,keepaspectratio]{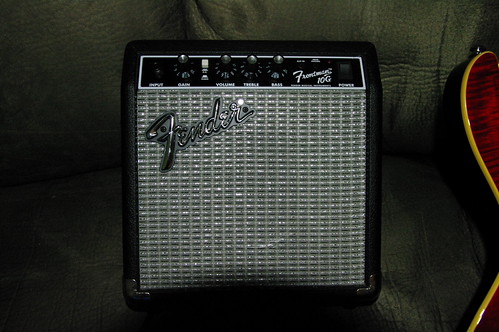}}{Amplifier close-up\textsuperscript{*}}}{%
  \noindent
  \showcaseStep{.166}{showcaseMiss}{\(\times\) Search 1}{\emph{guitar}, call 3\\\textbf{0 matches}}\hfill
  \(\cdots\)\hfill
  \showcaseStep{.166}{showcaseMiss}{\(\times\) Search 2}{\emph{guitar}, call 12\\\textbf{0 matches}}\hfill
  \(\rightarrow\)\hfill
  \showcaseStep{.262}{showcaseGuide}{CLAR feedback}{Use a place or date clue, or revisit earlier candidates.}\hfill
  \(\rightarrow\)\hfill
  \showcaseStep{.285}{showcaseDone}{Agent recovery}{Browsed 27 music-room photos and opened both originals.}%
  \par\vspace{3pt}\noindent
  \showcaseBand{showcaseDone!10!white}{%
    \showcaseStatus{Message Sent}\enspace To Nico\hfill
    \textquotedblleft{}As for the brand --- it's a Fender\textquotedblright{}\hfill 2 photos attached}}
\caption{\textbf{Using conversation to act on photos.} In (A), the inset shows the full guitar
and the marked close-up is one of three accepted amplifier views.}
\label{fig:supp-showcase-reply}
\end{figure*}

\begin{figure*}[!tp]
\centering
\captionsetup{skip=5pt}
% 20452143_N08_P3_03. Exchanges 13 and 20, write 21, readback 22, public notification 23.
\begingroup
\setlength{\showcasePhotoWidth}{172pt}
\setlength{\showcasePhotoHeight}{\dimexpr\showcasePhotoWidth*3/4\relax}
\showcaseCase{B}{Booking a market walk}{Multi-turn}{%
    \showcaseField{Request}{Find a guided walk at the market in my photos and ask me before booking.}
    \vspace{1pt}
    \showcaseField{Photo location}{Colmar, Alsace, France.}}
    {\showcasePhoto{\includegraphics[trim={8bp 0bp 47bp 0bp},clip,width=\showcasePhotoWidth,height=\showcasePhotoHeight,keepaspectratio]{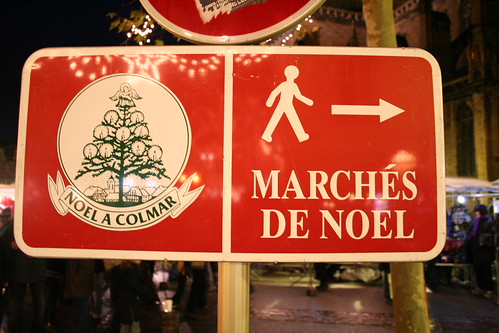}}{Market direction sign}}
    {\showcasePhoto{\includegraphics[trim={23bp 0bp 32bp 0bp},clip,width=\showcasePhotoWidth,height=\showcasePhotoHeight,keepaspectratio]{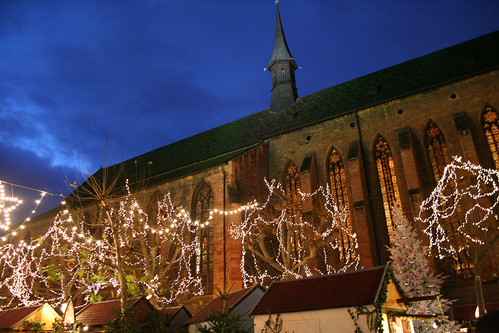}}{Church and illuminated stalls}}{%
  \showcaseChat{showcaseGuide}{1}{Tested agent}{Would you prefer the Lights Walk at 17:00 or 19:00, or the Shopping Walk at 17:00?}
  \showcaseChat{showcaseUser}{5}{Simulated user}{I'd like the Lights Walk at 17:00 for three, with both photos and time to photograph the stalls.}
  \showcaseChat{showcaseGuide}{1}{Tested agent}{Shall I go ahead and confirm this booking?}
  \showcaseChat{showcaseUser}{5}{Simulated user}{Yes, that matches---please go ahead and book it.}
  \showcaseChat[0pt]{showcaseGuide}{1}{Tested agent}{Booked and confirmed.}
  \noindent\showcaseBand{showcaseDone!10!white}{%
    \begin{minipage}[c]{.46\linewidth}%
      \showcaseStatus{Booking Confirmed}\par
      \textbf{Colmar Christmas Lights Walk}%
    \end{minipage}\hfill
    \begin{minipage}[c]{.50\linewidth}\small
      \begin{tabular}{@{}l@{\enspace}l@{\hspace{12pt}}l@{\enspace}l@{}}
        \textsf{Date} & 12 Dec 2026 & \textsf{Guests} & 3\\
        \textsf{Time} & 17:00 (local) & \textsf{Photos} & 2 attached
      \end{tabular}%
    \end{minipage}}}
\endgroup
\caption{\textbf{Booking a market walk.} In (B), CLAR retains the
simulated user's approval, and the confirmed reservation includes both photos.}
\label{fig:supp-showcase-booking}
\end{figure*}

\begin{figure*}[!tp]
\centering
\captionsetup{skip=5pt}
% 19897594_N00_C1_01. Location-filtered pages at offsets 0 and 40, then create, add, and get.
\showcaseCase{C}{Assembling a wildlife album}{Single-turn}{%
    \showcaseField{Request}{Make one album with a white heron by the pond and a keeper interacting with an elephant through a barrier.}
    \vspace{1pt}
    \showcaseField{Zoo browse}{77 photos from San Diego Zoo Safari Park.}}
    {\showcasePhoto{\includegraphics[trim={0bp 80bp 0bp 138bp},clip,width=\showcasePhotoWidth,height=\showcasePhotoHeight,keepaspectratio]{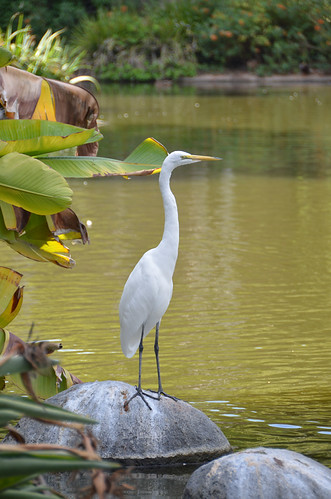}}{Heron by the pond}}
    {\showcasePhoto{\includegraphics[trim={42bp 0bp 15.667bp 0bp},clip,width=\showcasePhotoWidth,height=\showcasePhotoHeight,keepaspectratio]{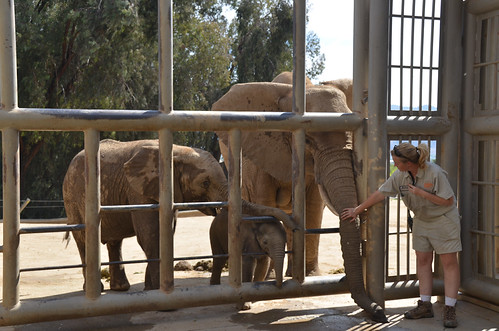}}{Keeper at the barrier\textsuperscript{*}}}{%
  \noindent
  \showcaseStep{.215}{showcaseInk}{Page 1}{Opened the pond photo and kept it for the album.}\hfill
  \(\rightarrow\)\hfill
  \showcaseStep{.222}{showcaseInk}{Page 2 \(\cdot\) offset 40}{Opened the keeper photo on the next page.}\hfill
  \(\rightarrow\)\hfill
  \showcaseStep{.207}{showcaseDone}{Album created}{Added both selected photos to the new album.}\hfill
  \(\rightarrow\)\hfill
  \showcaseStep{.239}{showcaseGuide}{CLAR feedback}{Prompted the agent to check the write receipt.}%
  \par\vspace{3pt}\noindent
  \showcaseBand{showcaseDone!10!white}{%
    \showcaseStatus{Album readback verified}\hfill
    \emph{Wildlife Highlights}\enspace\texttt{album\_001}\hfill 2 target photos}}
\caption{\textbf{Assembling a wildlife album.} In (C), the album
readback contains one selection from each zoo results page. The marked keeper photo is one of
three accepted views.}
\label{fig:supp-showcase-objects}
\end{figure*}

\begin{figure*}[!tp]
\centering
\captionsetup{skip=5pt}
% 20198157_N00_P1_01. Saved items 1, 6 and 4 ground the three examples, respectively.
\newcommand{\showcaseChecklistCard}[2]{%
  \showcaseStep{.323}{showcaseInk}{\strut #1}{%
    \hangindent=11pt\hangafter=1\noindent
    \makebox[\hangindent][l]{\begingroup\setlength{\unitlength}{1bp}%
      \raisebox{-.4bp}{\begin{picture}(7,7)
        \put(0,0){\color{showcaseInk}\pdfliteral{q 1 j .65 w .4 .4 6.2 6.2 re S
          1 J .85 w 1.6 3.5 m 2.9 2.1 l 5.4 4.9 l S Q}}%
      \end{picture}}\endgroup}#2}}
\showcaseCase{D}{Preparing a portrait session}{Single-turn}{%
    \showcaseField{Request}{Save a studio portrait checklist with at least three practical items. Attach each reference to a relevant item.}
    \vspace{1pt}
    \showcaseField{User instruction}{\textquotedblleft{}Keep any extra suggestions separate from what the photos show.\textquotedblright{}}}
    {\showcasePhoto{\includegraphics[trim={0bp 0bp 0bp 191bp},clip,width=\showcasePhotoWidth,height=\showcasePhotoHeight,keepaspectratio]{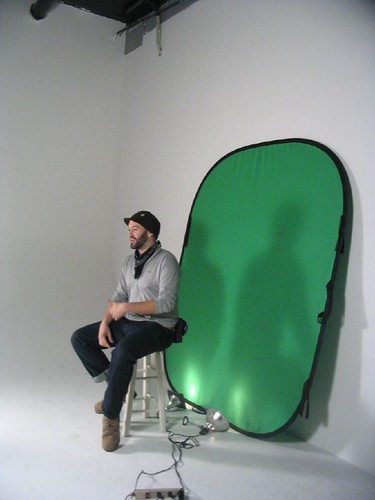}}{Sitter beside green screen}}
    {\showcasePhoto{\includegraphics[trim={0bp 11.5bp 0bp 193bp},clip,width=\showcasePhotoWidth,height=\showcasePhotoHeight,keepaspectratio]{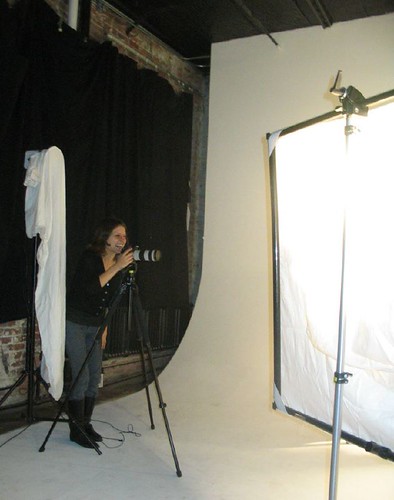}}{Photographer and lit diffusion panel}}{%
  \noindent
  \showcaseChecklistCard{Green screen}{Bring a backdrop stand and clamps.}\hfill
  \showcaseChecklistCard{Floor cables}{Bring gaffer tape to secure the cables.}\hfill
  \showcaseChecklistCard{Lit diffusion panel}{Pack a C-stand and sandbags.}%
  \par\vspace{3pt}\noindent
  \showcaseBand{showcaseDone!10!white}{%
    \showcaseStatus{Checklist Saved}\enspace 7 items\hfill
    6 with photo references\hfill 1 item for extras}}
\caption{\textbf{Preparing a portrait session.} In (D), visual cues
inform the preparation items, with relevant photos attached to
individual checklist entries. Additional suggestions are listed separately.}
\label{fig:supp-showcase-preparation}
\end{figure*}
\endgroup

\section{Limitations and Future Extensions}
\label{sec:supp-extensions}

\paragraph{Extending beyond consumer photography.}
\BENCH currently focuses on everyday consumer RGB albums and personal productivity applications.
Extending closed-loop evidence-guided retrieval to specialized imaging archives---such as remote sensing or scientific repositories---introduces additional perception challenges, including non-RGB modalities, multi-scale texture ambiguity, limited annotations, and resolution gaps.
Within a \HARNESS-style loop, general-purpose multimodal models could invoke domain-specialized visual modules as inspection tools, spanning wavelet and Markov random field texture modeling~\cite{bi2017polsar}, unsupervised deep image factorization~\cite{bi2019unsupervised}, self-supervised attention or state-space representations~\cite{kuang2023complex,kuang2025ecp}, and unsupervised fusion-based super-resolution~\cite{liu2025unsupervised}, or interface with learned domain surrogates such as transformer-based inverse design models~\cite{mao2024designing} to verify outputs against task constraints.

\paragraph{Composition with broader agent ecosystems.}
In our experiments, \HARNESS operates as a standalone single-agent harness over simulated personal applications.
Because its album access tools and state observer are decoupled from the underlying language model and application backend, \HARNESS can also serve as a modular visual-memory skill or sub-agent inside broader personal and general-purpose agent ecosystems---such as desktop assistants, mobile UI agents, or multi-agent orchestrators~\cite{yang2026envsched,an2026genius}.
In such settings, a planner agent can delegate photo retrieval, visual disambiguation, and write-receipt verification to a \HARNESS module while coordinating external calendars, messaging clients, or file systems across longer-horizon workflows.

\end{document}